\documentclass[10pt,twocolumn,letterpaper]{article}

\usepackage[pagenumbers]{cvpr} % To force page numbers, e.g. for an arXiv version

\definecolor{cvprblue}{rgb}{0.21,0.49,0.74}
\usepackage[pagebackref,breaklinks,colorlinks,allcolors=cvprblue]{hyperref}

\usepackage{algorithm}
\usepackage{algpseudocode}

\usepackage{booktabs}
\usepackage{graphicx}

\usepackage{array}

\usepackage{amssymb}

\def\confName{CVPR}
\def\confYear{2027}

\title{When the Trace Is the Memory:\\Revising Stale Visual Reasoning Without Forgetting}

\author{
Zhongxing Zhang$^{*}$,
Emily K. Vraga,
Jisu Huh,
Jaideep Srivastava$^{*}$\\
University of Minnesota, Twin Cities\\
{\tt\small \{zhan8889, ekvraga, jhuh, srivasta\}@umn.edu}
}

\begin{document}
\maketitle
% \begin{abstract}
% The ABSTRACT is to be in fully justified italicized text, at the top of the left-hand column, below the author and affiliation information.
% Use the word ``Abstract'' as the title, in 12-point Times, boldface type, centered relative to the column, initially capitalized.
% The abstract is to be in 10-point, single-spaced type.
% Leave two blank lines after the Abstract, then begin the main text.
% Look at previous \confName abstracts to get a feel for style and length.
% \end{abstract}
\begin{abstract}
Vision-language models (VLMs) can reason over sequential visual inputs, generating textual reasoning traces that support subsequent decisions. When an earlier frame is updated after other frame images have been removed from context, the reasoning trace becomes the only remaining memory of those images. It creates a fundamental challenge: discarding the trace loses visual information of unchanged frames, while retaining it preserves stale reasoning that can bias subsequent reasoning. To address this challenge, we propose \textbf{ReX} (Re-derive and Excise), a training-free framework for revising stale visual reasoning while preserving relevant visual memory. First, ReX re-derives the reasoning segment associated with the updated frame. It then employs a total-effect likelihood contrast to identify affected tokens in subsequent reasoning and iteratively removes the segments containing them. Experiments on 8 VLMs from 3 model families (4–38B) demonstrate that ReX improves pair accuracy over direct-effect excision by 12.2 and 17.2 percentage points, over trace truncation by 15.9 and 15.5 points, and over re-derivation by 4.4 and 4.5 points, respectively. Together, these results demonstrate that selectively revising stale reasoning can improve adaptation to visual updates while preserving information about unchanged visual evidence.
\end{abstract}    

\begin{figure*}[t]
    \centering
    \includegraphics[width=\linewidth]{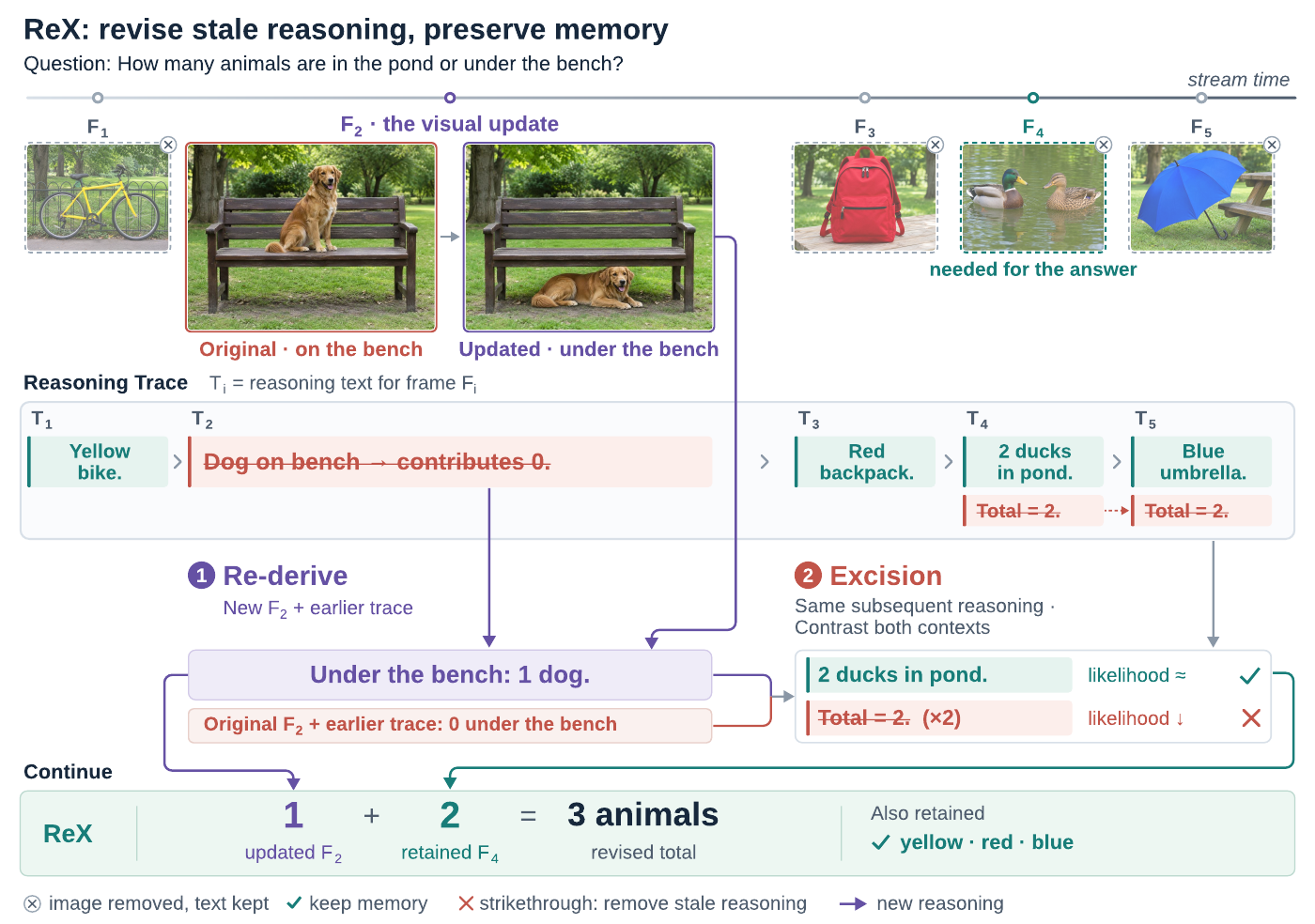}
    \caption{\textbf{Selective revision of a reasoning trace.}
    ReX updates stale reasoning while preserving information
    from unchanged frames.}
    \label{fig:teaser}
\end{figure*}

\section{Introduction}
\label{sec:intro}

Vision-language models (VLMs) can process sequential visual inputs, such as charts, documents, or video frames, and generate reasoning after each frame~\citep{chen2024videollmonline,wei2022chain}. However, when an earlier frame is updated, the model may need to revise its reasoning after other frame images have been removed from context. In this setting, the reasoning trace becomes the only remaining textual memory of those frames. It poses a critical challenge: how can a VLM revise stale reasoning without losing memory about unchanged visual inputs?

As illustrated in \cref{fig:teaser}, updating a frame can invalidate conclusions that have been carried into subsequent reasoning. But, the same reasoning trace preserves information from other frames needed for the final answer. Existing revision strategies struggle to balance these requirements. Restarting or truncating the trace removes stale reasoning but also discards the memory of unchanged frames. Similarly, masking prior reasoning, such as FSAF~\citep{fsaf2026}, removes access to that memory. In contrast, keeping the trace, appending a correction, or regenerating the updated segment preserves the memory but leaves stale reasoning that can impact subsequent predictions. Therefore, revising the reasoning trace requires selectively removing outdated reasoning while preserving valid information.

To address this challenge, we propose \textbf{ReX} (\textbf{Re-derive and Excise}), a training-free framework for revising stale visual reasoning while preserving memory. First, ReX regenerates the reasoning segment associated with the updated frame. Second, it uses a \emph{total-effect likelihood contrast} to identify affected tokens in subsequent reasoning and iteratively removes the relevant textual reasoning. Specifically, ReX compares the likelihood of the same subsequent reasoning under two contexts: the original frame with its re-derived reasoning, and the updated frame with its corresponding re-derivation. Based on the changes in both visual input and reasoning, the contrast scheme can capture outdated reasoning information carried into subsequent segments, which a direct-effect contrast may miss. ReX relies only on the model's generations and likelihoods, without additional training or task-specific rules, which requires both the original and updated versions of the changed frame at revision time.

Visual reasoning revision becomes more challenging when an answer depends on information from multiple frames. For independent questions, the updated frame can be reconsidered separately, while information about unchanged frames can be recovered from the retained reasoning trace. However, many reasoning tasks require combining information across frames. For example, a financial calculation may depend on values from different frames, where updating one value requires revising the calculation while preserving the unchanged values. This creates a more challenging setting in which the model must revise stale reasoning without losing information needed for the updated answer. To study these settings, we introduce \emph{KeyFrames-Stream} for independent-frame reasoning and \emph{REX-J} for joint cross-frame reasoning based on real FinQA tables~\citep{chen2021finqa}.

To sum up, our main contributions are summarized as follows:
\begin{itemize}
    % \item We introduce a visual reasoning revision setting where the reasoning trace serves as the remaining textual memory of unchanged frames, and develop KeyFrames-Stream to evaluate reasoning revision and memory retention.
    \item We propose a training-free framework, ReX, that re-derives reasoning for updated frames and selectively removes stale reasoning through a total-effect likelihood contrast, while preserving valid memory from unchanged frames.

    % \item We identify the limitations of independent-frame evaluation through a routing baseline and introduce REX-J, a joint cross-frame reasoning task that evaluates revision when updated and unchanged visual information contribute to the same reasoning result.
    \item We introduce a visual reasoning revision setting where the reasoning trace serves as the remaining textual memory of unchanged frames, and develop KeyFrames-Stream and REX-J to evaluate reasoning revision and memory retention in independent-frame and joint cross-frame reasoning tasks, respectively.
    
    \item We demonstrate the effectiveness of ReX through two experimental settings across eight VLMs from three model families (Qwen3.5, Qwen3-VL, and InternVL), spanning 4--38B parameters, including six models evaluated in thinking mode, showing improvements over direct-effect excision, trace truncation, and re-derivation.
\end{itemize}

\section{Related Work}
\label{sec:related}
% Citation status: the 2025--26 arXiv entries below were checked against their arXiv abstract pages on 15 Nov 2026
% (FSAF's evidence rules and mask against its Sec. 3, Eq. 8 and App. C.3; VS-Bench construction against its Sec. 3.3 and 5.4).

\paragraph{Streaming visual inputs and memory.} Streaming VLMs process sequential visual inputs to support online reasoning and dialogue~\citep{chen2024videollmonline}. Memory-augmented approaches, such as MA-LMM~\citep{he2024malmm}, preserve information from prior frames through compact visual representations for long-term understanding. These methods focus on processing visual streams and retaining historical information. In contrast, ReX studies reasoning revision after an earlier frame is updated and other frame images have been removed from context, leaving the generated reasoning trace as the only remaining textual memory of unchanged frames.

\paragraph{Visual updates and stale reasoning.} Prior studies show that VLMs usually rely on previously generated reasoning traces even after visual inputs change. VisualSwap~\citep{visualswap2026} asks whether VLMs reconsider visual evidence after an image is replaced, and introduces VS-Bench to evaluate reasoning under visual updates. FSAF~\citep{fsaf2026} suggests textual shortcuts in prior reasoning and mitigates their impact by masking attention to the previous results. These methods focus on single-image settings, where discarding prior reasoning does not remove information about other frames. In contrast, ReX explores sequential visual reasoning where the reasoning trace serves as the remaining textual memory of unchanged frames. Rather than discarding the entire trace, ReX selectively removes stale reasoning while preserving valid information.

\paragraph{Revising reasoning and preserving memory.}
Existing approaches modify preserved information at different levels. For instance, knowledge editing updates associations in model parameters~\citep{meng2022locating}, with subsequent studies examining how such changes affect related facts~\citep{zhong2023mquake,cohen2024ripple}. Context-editing approaches revise retained context by appending corrections to KV-cache representations~\citep{notes2026}, erasing selected context from the KV cache~\citep{kveraser2026}, or updating reasoning outputs through dependency maps~\citep{groundedcont2026}. In contrast, prompt-based methods, including self-refinement~\citep{madaan2023selfrefine} and self-correction~\citep{huang2024cannot}, rely on the model to identify or resolve errors in its reasoning. In-context knowledge editing updates factual knowledge through demonstrations without modifying model parameters~\citep{zheng2023ike}, while Belief-R studies how language models revise conclusions when new evidence becomes available~\citep{wilie2024belief}. When updated information is available, facts preserved in the reasoning trace can also be restated and used for recomputation, as in recap-based approaches~\citep{laban2026lost}. BiMind~\citep{zhang2026bimind} separates content-internal reasoning from knowledge-augmented reasoning through a dual-head architecture for incorrect information detection. However, ReX addresses a different line within the generated reasoning trace: stale reasoning affected by visual updates and valid information from unchanged frames. Rather than separating reasoning through model architecture, ReX directly revises the trace through re-derivation and selective removal. It regenerates reasoning for the updated frame and selectively removes affected subsequent segments using the model's likelihoods, without modifying model parameters or constructing dependency maps. In addition, we evaluate fact-based recomputation as an alternative in our joint cross-frame setting.

\paragraph{Attributing changes in reasoning.}
The impact of intermediate reasoning on model predictions has been examined through several methods. Faithfulness studies analyze this impact by truncating or modifying reasoning traces~\citep{lanham2023faithfulness,turpin2023unfaithful}. Causal mediation analysis separates direct effects from changes that propagate through intermediate representations~\citep{pearl2001direct,vig2020causal}. Likelihood-based attribution methods estimate the contributions of individual reasoning steps through probability comparisons.~\citep{attricot2026}. Thought Anchors~\citep{bogdan2025thoughtanchors} further investigates sentence-level impact on subsequent reasoning through counterfactual and attention-based interventions. Unlike these methods that focus on the impact of reasoning steps, ReX employs the total-effect likelihood contrast to guide selective reasoning revision. By comparing the same subsequent reasoning under the original and updated frames, each paired with its corresponding re-derived reasoning, ReX identifies likelihood changes caused by the visual update and iteratively removes affected sentences while preserving the remaining trace as memory.

% \section{Final copy}

% You must include your signed IEEE copyright release form when you submit your finished paper.
% We MUST have this form before your paper can be published in the proceedings.

% Please direct any questions to the production editor in charge of these proceedings at the IEEE Computer Society Press:
% \url{https://www.computer.org/about/contact}.

\section{Method}
\label{sec:method}
We introduce ReX (Re-derive and Excise), a training-free framework for revising stale visual reasoning while preserving information from unchanged frames. As illustrated in \cref{fig:teaser}, ReX first regenerates reasoning for the updated frame, then uses a total-effect likelihood contrast to selectively remove affected subsequent reasoning. In this section, we first define the revision setting and then describe each step of ReX.

\subsection{Problem Setting}
\label{sec:problem}

Given a sequence of visual inputs $F_1,\ldots, F_N$ and a question $q$, which contains independent questions for individual frames or requires reasoning across multiple frames. The frames arrive sequentially, and the VLM generates a reasoning segment $T_j$ after receiving each frame $F_j$. During the initial sequence, all preceding frame images remain in context, and thus each segment is generated using the available visual inputs and prior reasoning. The generation procedure $G$ follows a fixed segment rule, including a token budget and stopping condition.

After the sequence, frame $F_k$ is updated to $F_k'$. At revision time, the other frame images have been removed from context, while their frame labels and reasoning segments remain available. The reasoning trace therefore serves as the only remaining textual memory of unchanged frames. Therefore, our goal is to revise reasoning affected by $F_k'$ while retaining information about the other frames. For joint questions, the revised answer must combine updated and unchanged information.

Let $\ell_j$ denote the textual identifier of frame $F_j$ (e.g., ``Frame $j$:''). For an update at position $k$, we define the revision-time prefix $P_k$, the context $B_k(F)$, and the subsequent reasoning trace $L_{>k}$ as:

\begin{equation}
\begin{aligned}
P_k &= q \Vert \ell_1 \Vert T_1 \Vert \cdots
       \Vert \ell_{k-1} \Vert T_{k-1},\\
B_k(F) &= P_k \Vert \ell_k \Vert F,
\quad F\in\{F_k,F_k'\},\\
L_{>k} &= \ell_{k+1} \Vert T_{k+1}
       \Vert \cdots \Vert \ell_N \Vert T_N,
\end{aligned}
\label{eq:revision_context}
\end{equation}
where $\Vert$ denotes concatenation of prompt components. The prefix $P_k$ contains only text, and $L_{>k}$ preserves the reasoning generated after frame $k$. ReX updates the reasoning associated with $F_k$ and selectively revises $L_{>k}$, without removing the unchanged reasoning in $P_k$. We assume that both the original frame $F_k$ and updated frame $F_k'$ are available for comparison, while the final continuation uses $F_k'$.

\subsection{ReX: Re-derive and Excise}
\label{sec:rex}

ReX consists of three steps: re-deriving reasoning for the updated frame, identifying affected subsequent reasoning, and selectively removing stale text before continuation.

\paragraph{Step 1: Re-derive the updated reasoning.}
Updating the visual input does not automatically correct the reasoning generated from the original frame. ReX therefore regenerates the reasoning segment under both the original and updated frames. Let $S_k'$ and $S_k^\circ$ denote the reasoning segments generated under the updated frame $F_k'$ and original frame $F_k$, respectively:

\begin{equation}
S_k' = G\big(B_k(F_k')\big), \qquad
S_k^\circ = G\big(B_k(F_k)\big).
\label{eq:rederive}
\end{equation}
ReX replaces $T_k$ with $S_k'$, while using $S_k^\circ$ only as a reference for the subsequent likelihood contrast. Both segments are generated using the same revision-time prefix and generation settings, ensuring a consistent comparison between the original and updated contexts.

\paragraph{Step 2: Identify affected subsequent reasoning.}
Re-deriving the updated segment alone may leave stale reasoning in subsequent segments. For example, a later calculation may repeat a conclusion derived from the original frame, even when other information in the same segment remains valid. To identify affected tokens, ReX introduces a \emph{total-effect likelihood contrast} that compares subsequent reasoning under the original and updated contexts. Let $x_1,\ldots,x_m$ denote the tokens of $L_{>k}$, excluding its initial frame label $\ell_{k+1}$. For each token $x_j$, we compute the total-effect likelihood contrast $\Delta_j^{TE}$:

\begin{equation}
\begin{aligned}
\Delta_j^{TE} = {}&
\log p\big(x_j \mid B_k(F_k'),S_k',x_{<j}\big)\\
&-\log p\big(x_j \mid B_k(F_k),S_k^\circ,x_{<j}\big),
\end{aligned}
\label{eq:total_effect}
\end{equation}
where $p$ denotes the VLM's conditional token probability and $x_{<j}$ represents the preceding tokens in the same subsequent reasoning. Both contexts evaluate identical text, and therefore the contrast measures how the visual update and its re-derived reasoning change the likelihood of each token.

The total-effect contrast follows the distinction between direct and mediated effects~\citep{pearl2001direct}. Unlike a direct-effect contrast that changes only the image while keeping the associated reasoning fixed, ReX considers changes in both the visual input and its re-derived reasoning. This allows the contrast to capture stale conclusions carried through subsequent reasoning, such as repeated answers or calculations that may remain supported by the original reasoning even after the image changes.

\paragraph{Step 3: Selective removal and continuation.}
ReX flags tokens whose likelihood decreases beyond a fixed threshold:

\begin{equation}
\mathcal{F}=\{j:\Delta_j^{TE}<-\tau\},
\qquad \tau=\ln 10.
\label{eq:flags}
\end{equation}
The threshold selects tokens whose conditional likelihood under the updated context is less than one-tenth of their likelihood under the original context. ReX then removes non-structural sentences containing flagged tokens, while preserving the remaining reasoning as textual memory.

To preserve the structure of $L_{>k}$, ReX retains frame identifiers $\ell_j$ ($j>k$) and sentences without letters or digits. It also protects the first sentence of the subsequent reasoning when its initial token merges with the preceding context. Let $X^{(r)}$ denote the remaining text after $r$ removal rounds, initialized from $L_{>k}$ without its first frame identifier $\ell_{k+1}$. Since stale reasoning may be repeated across segments, ReX recomputes $\Delta_j^{{TE}}$ over $X^{(r)}$ and removes eligible sentences containing flagged tokens. This process stops when $X^{(r+1)}=X^{(r)}$ or after $R=8$ rounds.

Finally, the model continues from the updated frame, its re-derived reasoning $S_k'$, and the remaining subsequent text, using the same continuation budget as the comparison methods. The complete procedure is summarized in \cref{alg:rex}.

\begin{algorithm}[t]
\caption{ReX: Re-derive and Excise}
\label{alg:rex}
\small
\begin{algorithmic}[1]
\Require Prefix $P_k$, frames $F_k,F_k'$, subsequent reasoning $L_{>k}$, model $p$, generator $G$
\Statex \textbf{Parameters:} $\tau=\ln 10$, $R=8$

\State $S_k'\gets G(B_k(F_k'))$
\State $S_k^\circ\gets G(B_k(F_k))$

\If{$k=N$}
    \State \Return continuation from $B_k(F_k')\Vert S_k'$
\EndIf

\State $X\gets L_{>k}$ without the initial identifier $\ell_{k+1}$

\For{$r=1,\ldots,R$}
    \State Compute $\Delta_j^{{TE}}$ for each token $x_j\in X$ using \cref{eq:total_effect}
    \State $\mathcal{F}\gets\{j:\Delta_j^{{TE}}<-\tau\}$
    \State $X_{\mathrm{prev}}\gets X$
    \State Remove eligible sentences containing flagged tokens from $X$
    \If{$X=X_{\mathrm{prev}}$}
        \State \textbf{break}
    \EndIf
\EndFor

\State \Return continuation from
\Statex \hspace{\algorithmicindent}$B_k(F_k')\Vert S_k'\Vert\ell_{k+1}\Vert X$

\end{algorithmic}
\end{algorithm}

\subsection{Properties and Scope}
\label{sec:rex_scope}

\paragraph{Assumptions.}
ReX requires the original frame $F_k$ at revision time to generate $S_k^\circ$ and compute the total-effect likelihood contrast. However, every final continuation uses only the updated frame $F_k'$. This setting applies to visual updates where the original image remains available for comparison, such as corrected charts or revised documents.

ReX relies only on the model's generations and likelihoods, without additional training, ground-truth labels, answer parsers, or task-specific rules. When no subsequent sentences are removed, ReX reduces to re-derivation followed by the unchanged subsequent reasoning (Splice). In the single-frame setting, ReX reduces to restarting from the updated frame.

\paragraph{Controlled variants.}
We consider three variants to separate the contributions of re-derivation and selective removal. \textbf{ReXT} replaces the reference $S_k^\circ$ with the original segment $T_k$. \textbf{ReXD} uses a direct-effect contrast that keeps $T_k$ fixed under the original and updated frames, while continuing from $S_k'$ as in ReX. In comparison, \textbf{ExC} applies direct-effect excision over the original segment $T_k$ and subsequent reasoning $L_{>k}$, without re-deriving $T_k$. Finally, \textbf{SpliceRand} randomly removes non-structural sentences totaling at least the number of tokens removed by ReX, allowing us to isolate the effect of targeted removal from the amount of text removed.

% \paragraph{Computational cost and limitations.}
% ReX requires two segment generations ($S'$ and $S^\circ$) and two teacher-forced scoring passes over the subsequent reasoning per removal round. ReX and the re-derivation-based controls share $S'$ and use matched continuation budgets.

% The likelihood contrast provides a signal for selective removal rather than a guarantee of precise identification of stale reasoning. In particular, removing a sentence containing both stale reasoning and valid information can also remove useful memory. We evaluate these trade-offs in our experiments.

% Combined Experiments section; all main-text tables are written inline.
% Replace the original combined setup/results section with this file.
% Requires booktabs, graphicx, natbib, and cleveref in the document preamble.
% Bibliography keys and app:* references are inherited from the source project.
% Numeric estimates and confidence intervals are preserved as reported;
% paired differences are not recomputed from rounded method-level means.
% Removed main-text tables: tab:jointmodels (alias tab:jointfull) and tab:kst.
% Update any references to those tables elsewhere in the manuscript.
% The retained tab:jointall alias now denotes selected controlled comparisons;
% revise any external wording that calls it the complete REX-J results table.
\providecommand{\ReX}{ReX}
\providecommand{\ci}[2]{\ensuremath{\, [#1,\;#2]}}

\section{Experiments}
\label{sec:experiments}
We evaluate how ReX balances revision of stale visual reasoning with memory retention from unchanged frames. Our experiments assess (i) the effectiveness of ReX in balancing reasoning revision and memory retention, (ii) the contributions of total-effect selective removal beyond re-derivation, direct-effect removal, and random deletion, and (iii) its effectiveness on longer reasoning traces and joint cross-frame reasoning tasks.

\subsection{Experimental Setup}
\label{sec:setup}

\paragraph{Evaluation settings.}
Here, we evaluate the independent-frame revision and joint cross-frame reasoning (\cref{tab:beds}). In \emph{KeyFrames-Stream}, each frame has an independent question. Frames arrive sequentially, with preceding images available during initial reasoning. After frame $F_k$ is updated, the other images are removed from context, leaving their reasoning segments as textual memory. We construct the KS-R and KS-R2c three-frame beds using VS-Bench edits of MathVista~\citep{visualswap2026,lu2024mathvista}, and longer episodes (KS-L, KS-L7, KS-LF) using the same sequential-revision setting. KS-LF includes previously unseen update images from MathVerse, MATH-Vision, and MMMU-Pro~\citep{zhang2024mathverse,wang2024mathvision,yue2024mmmupro}.
% The source benchmarks provide the answers; we add no annotations.

An additional turn-based evaluation, \emph{KS-T}, presents each frame as a separate user turn. It evaluates five VLMs, including 27--38B models, on the 134 KS-R and KS-R2c episodes per model. Visible replies provide the memory of images removed during revision.

In \emph{REX-J}, the answer requires information from multiple frames. Each episode is based on a FinQA table and a program combining two values through one to three arithmetic steps~\citep{chen2021finqa}. Frame~2 contains a value $P$, Frame~3 contains $R$, and Frame~1 contains an unrelated value from the same table. The update replaces $P$ with $P'=fP$, where $f\in\{0.6,0.7,1.4,1.6\}$; the updated answer follows from re-executing the original program. All three frames are presented as separate chat turns, and the model's visible replies serve as memory during revision. The final question tests the revised joint calculation and two unchanged facts. Episodes are split by company into DEV (35) and CONF (148 episodes from 81 companies); CONF was untouched before the initial evaluation. Answers are determined from the original table and executable program.

\begin{table}[t]
\centering\small
\setlength{\tabcolsep}{3pt}
\resizebox{\columnwidth}{!}{%
\begin{tabular}{@{}llrrl@{}}
\toprule
Bed & Frames / update & Episodes & Models & Evidence grade \\
\midrule
KS-R & 3 / frame 2 & 54 & 5 & confirmation \\
KS-R2c & 3 / frame 2 & 80 & 5 & confirmation$^\dagger$ \\
KS-L & 5 / $k\in\{2,4\}$ & 80$\times$2 & 3 & registered$^\ddagger$ \\
KS-L7 & 7 / $k\in\{2,4,6\}$ & 80$\times$3 & 3 & registered$^\ddagger$ \\
KS-LF & 5 / $k\in\{2,4\}$ & 101$\times$2 & 1 & confirmation$^\dagger$ \\
KS-T & 3 turns / frame 2 & 134 & 5 & confirmation \\
REX-J & 3 turns / frame 2 & 148 & 3 & confirmation \\
\bottomrule
\end{tabular}}
\caption{\textbf{Evaluation settings.} Episodes per model; paired update positions on longer beds. $^\dagger$New updates, reused memory frames. $^\ddagger$Registered compositions of reused items. KS-T reuses 134 confirmation episodes with turn-based inputs. REX-J reports the initial evaluation on unread, company-separated episodes.}
\label{tab:beds}
\end{table}

\paragraph{Comparison methods.}
For KeyFrames-Stream, we evaluate Qwen3.5-4B and -9B (thinking)~\citep{qwen35}, Qwen3-VL-8B-Thinking and -Instruct~\citep{qwen3vl}, and InternVL3.5-8B~\citep{internvl35}. We use greedy decoding with vLLM~\citep{kwon2023vllm}, a maximum of 1{,}024 tokens per reasoning segment and continuation, and 256 answer tokens. KS-T evaluates Qwen3.5-9B/27B, Qwen3-VL-8B/32B-Thinking, and InternVL3-38B. REX-J evaluates Qwen3.5-9B, Qwen3-VL-8B-Thinking, and InternVL3.5-8B; its generation settings are detailed in the appendix.

Our controls include: \textbf{Keep} (unchanged reasoning trace), \textbf{Cut0} (discard subsequent reasoning and restart from the update), \textbf{Splice} (re-derive the updated segment but retain subsequent reasoning), and \textbf{ExC} (direct-effect excision without re-derivation). To examine the removal strategy, we compare with \textbf{ReXD} (direct-effect removal after the same re-derivation as \ReX{}) and \textbf{SpliceRand} (random removal of at least as many tokens as \ReX{}). The REX-J comparisons additionally use \textbf{FactRoute} (recover facts from preceding replies and recompute) and \textbf{Rewrite} (rewrite subsequent reasoning after the same re-derivation). Other controls and implementation details are described in the appendix.

\paragraph{Evaluation metrics.}
On three-frame independent-slot beds, \emph{pair accuracy} requires both the updated frame's answer to be correct and the subsequent frame's answer to remain correct. On longer beds, $U$ measures correctness on the updated slot, LATER measures correctness on subsequent slots, and OLDU measures repetition of the original answer. On REX-J, $J$ requires the revised joint calculation and both unchanged facts to be correct. The memory metric $M$ requires both unchanged facts to be correct, and \emph{outdated} records repetition of the original joint answer. KS-T uses independent-frame pair accuracy.

We report 95\% bootstrap confidence intervals (CI) for independent-frame contrasts, clustered by episode on three-frame beds and by base on longer episodes. REX-J intervals are clustered by entity. The REX-J comparisons against FactRoute and Rewrite use Bonferroni-adjusted 97.5\% intervals; the controlled secondary comparisons reported below use 95\% intervals. Reused memory items can narrow episode-clustered intervals; dependence-aware checks are provided in the appendix. We separate initial confirmation results from registered tests on reused items and exploratory follow-ups on already evaluated episodes.
% \paragraph{Protocol checks.}\label{sec:protocol}
% The three-frame DEV checks used an anchor model, with all five models included in the confirmation readouts; longer beds required a per-model trace-memory check. Confirmation proceeded after the DEV localization gate failed, departing from its registered follow-up action; the confirmation sets had not been used for method selection. We therefore evaluate end-to-end revision success without claiming precise sentence-level localization. The main REX-J methods and prompts were frozen before the initial DEV and CONF evaluations. Selection and dependency details are given in \cref{app:protocol,app:cluster}.

\subsection{Revision and Memory Retention}
\label{sec:results}
\label{sec:conf}
\begin{figure*}[t]
    \centering
    \includegraphics[width=\textwidth]{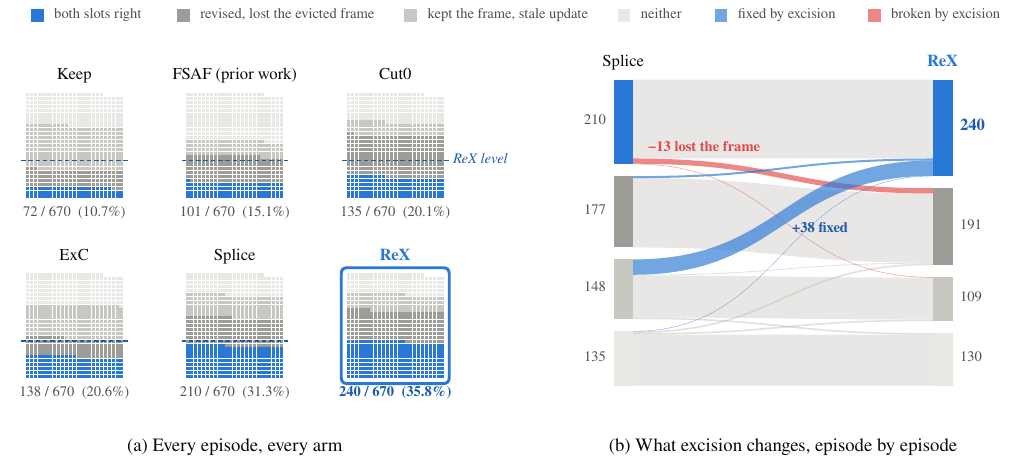}
    \caption{
    \textbf{Revision--retention outcomes on KS-R and KS-R2c.}
    Results pool 134 episodes evaluated with five VLMs, giving 670 model--episode outcomes. (a) Outcome distributions across revision strategies; blue marks correct answers on both the updated and retained slots. FSAF denotes our deletion-based port of its whole-response mask~\citep{fsaf2026}. (b) Paired transitions from Splice to \ReX{}, increasing the both-correct count from 210 to 240. Highlighted annotations identify selected transitions. Split-wise estimates and paired confidence intervals are reported in \cref{tab:conf}.
    }
    \label{fig:rex_hero}
\end{figure*}

\begin{table}[t]
\centering\small
\setlength{\tabcolsep}{3.2pt}
\resizebox{\columnwidth}{!}{%
\begin{tabular}{@{}lcc@{}}
\toprule
 & KS-R & KS-R2c \\
 & 54 episodes $\times$ 5 models & 80 episodes $\times$ 5 models \\
\midrule
\multicolumn{3}{@{}l}{\emph{Pair accuracy [95\% CI]}} \\
Keep & .115\ci{.078}{.156} & .102\ci{.070}{.135} \\
Cut0 & .200\ci{.148}{.256} & .203\ci{.152}{.255} \\
ExC & .237\ci{.185}{.289} & .185\ci{.142}{.230} \\
Splice & .315\ci{.252}{.381} & .312\ci{.260}{.365} \\
ReXD & .319\ci{.256}{.381} & .318\ci{.265}{.370} \\
SpliceRand & .322\ci{.259}{.385} & .315\ci{.265}{.367} \\
\textbf{\ReX{}} & \textbf{.359}\ci{.289}{.430} & \textbf{.357}\ci{.300}{.415} \\
\midrule
\multicolumn{3}{@{}l}{\emph{Pair-accuracy differences}} \\
\ReX{}$-$ExC & $+.122$\ci{+.052}{+.196} & $+.172$\ci{+.120}{+.228} \\
\ReX{}$-$Cut0 & $+.159$\ci{+.096}{+.226} & $+.155$\ci{+.102}{+.210} \\
\ReX{}$-$Splice & $+.044$\ci{+.011}{+.078} & $+.045$\ci{+.013}{+.075} \\
\midrule
\multicolumn{3}{@{}l}{\emph{Additional controlled pair-accuracy differences}} \\
\ReX{}$-$ReXD & $+.041$\ci{+.007}{+.074} & $+.040$\ci{+.007}{+.072} \\
\ReX{}$-$SpliceRand & $+.037$\ci{+.011}{+.063} & $+.043$\ci{+.015}{+.070} \\
\bottomrule
\end{tabular}}
\caption{\textbf{Independent-slot revision and retention.} Pair accuracy requires both answers to be correct. Results pool five VLMs with episode-clustered bootstrap intervals. See the appendix for dependence checks, additional variants, and per-model results.}
\label{tab:conf}
\end{table}

\paragraph{Improved joint revision--retention accuracy.}
Across the two confirmations and five VLMs, \ReX{} increases jointly correct outcomes from 210/670 (31.3\%) with Splice to 240/670 (35.8\%) (\cref{fig:rex_hero}). \cref{tab:conf} reports the split-wise estimates and paired comparisons. All three comparisons have positive 95\% confidence intervals on both sets. Because pair accuracy requires correct answers for both the updated and unchanged frames, these gains measure revision together with retained information. The ReX--Cut0 comparison supports preserving useful textual memory, while the ReX--Splice comparison shows that removing selected subsequent reasoning adds value after re-derivation.
% \paragraph{Auxiliary update baselines.}
% Two additional baselines from the frozen harness supply an update note (KeepNoteL) or append the updated frame while retaining all images (ApL). In pooled post hoc paired comparisons, \ReX{} exceeds KeepNoteL by 19.3 points on each confirmation and ApL by 11.1 and 8.7 points. These auxiliary comparisons use separate runs; their implementations and model-specific outcomes are detailed in \cref{app:note}.

\subsection{Selective Removal}
\label{sec:mech}

\paragraph{Total-effect contrast and targeted removal.}
ReX and Splice use the same re-derived segment, weights, updated image, and continuation budget; they differ in selective removal of subsequent text. The paired transitions in \cref{fig:rex_hero}(b) include
38 model--episode outcomes changing from retention-only
correctness under Splice to correctness on both slots under \ReX{}. The positive ReX--Splice contrasts isolate the added value of the removal step within this revision procedure. With re-derivation held fixed, ReX improves over ReXD by 4.1 and 4.0 points, and over SpliceRand by 3.7 and 4.3 points (\cref{tab:conf}). These results show the task-level value of the total-effect scoring and removal strategy against the direct-effect and random-deletion controls.

\paragraph{Downstream stale conclusions.}
Among subsequent sentences restating the original answer, ReX removes 29 of 49 on KS-R and 44 of 85 on KS-R2c; ReXD removes 3 of 49 and 1 of 85. A readout-only pattern identifies these restatements and is not used to make removal decisions. Our analysis shows that ReX removes more subsequent sentences restating the original answer using the total-effect likelihood contrast. The end-to-end comparisons above establish task benefit.

\subsection{Longer Reasoning Traces}
\label{sec:long}

\begin{table}[t]
\centering\small
\setlength{\tabcolsep}{3pt}
\resizebox{\columnwidth}{!}{%
\begin{tabular}{@{}lccc@{}}
\toprule
\multicolumn{4}{@{}l}{\emph{Five frames: ReX--Splice update accuracy at $k=2$}} \\
Bed & Models & Difference & 95\% CI \\
\midrule
KS-L & 3 & $+.217$ & $[+.158,+.279]$ \\
KS-LF & 1 (9B) & $+.178$ & $[+.099,+.257]$ \\
\midrule
\multicolumn{4}{@{}l}{\emph{Seven frames (KS-L7): descriptive pooled results}} \\
Later segments & Splice OLDU & \ReX{} OLDU & $\Delta U$ \\
\midrule
1 & .250 & \textbf{.100} & $+.133$ \\
3 & .383 & \textbf{.163} & $+.212$ \\
5 & .404 & \textbf{.208} & $+.175$ \\
\bottomrule
\end{tabular}}
\caption{\textbf{Revision with longer traces.} Top: updating frame~2 leaves three later segments; intervals are base-clustered. KS-L uses registered compositions of reused items; KS-LF uses 101 unseen updates with reused memory frames on Qwen3.5-9B. Bottom: descriptive seven-frame results; OLDU measures old-answer repetition, and $\Delta U$ is the ReX--Splice update-accuracy gain. Dependence and length analyses are in the appendix.}
\label{tab:long}
\end{table}

\paragraph{Improved revision with retained reasoning.}
On KS-L, updating frame~2 leaves three subsequent reasoning segments. \ReX{} improves update accuracy over Splice by $+.217$\ci{+.158}{+.279} and retains later-frame information better than Cut0 (LATER .633 versus .306). Its update-accuracy gain over Splice is $+.087$ when updating frame~4, leaving one subsequent segment. The difference between these gains is $+.129$\ci{+.058}{+.204}, with the same sign across all three models. KS-LF confirms a positive update-accuracy gain of $+.178$\ci{+.099}{+.257} on 101 unseen update items with Qwen3.5-9B. It presents an excision benefit on new update items.

\paragraph{Reduced persistence of outdated answers.}
In seven-frame episodes, ReX reduces the outdated-answer rate from .250 to .100, from .383 to .163, and from .404 to .208 with one, three, and five subsequent segments, respectively (\cref{tab:long}). The corresponding update-accuracy gains over Splice are $+.133$, $+.212$, and $+.175$, where these pooled results support ReX at each tested length.

\subsection{Joint Cross-Frame Revision}
\label{sec:joint}

\paragraph{From separate answers to a joint calculation.}
\label{sec:route}
A per-slot router can match ReX on independent questions by combining the updated answer from Cut0 with unchanged answers from Splice. REX-J therefore tests a joint calculation requiring both the new Frame-2 value and information retained from Frame~3. The metric $J$ additionally requires both unchanged facts to remain correct.

\begin{table}[t]
\centering\small
\setlength{\tabcolsep}{4pt}
\resizebox{\columnwidth}{!}{%
\begin{tabular}{@{}lccc@{}}
\toprule
Method & $J\uparrow$ & \multicolumn{2}{c}{old$\downarrow$} \\
\midrule
Keep & .182 & \multicolumn{2}{c}{.428} \\
Splice & .243 & \multicolumn{2}{c}{.378} \\
ReXD & .246 & \multicolumn{2}{c}{.374} \\
SpliceRand & .261 & \multicolumn{2}{c}{.268} \\
\textbf{\ReX{}} & \textbf{.356} & \multicolumn{2}{c}{\textbf{.153}} \\
\midrule
\multicolumn{4}{@{}l}{\emph{Secondary paired contrasts on $J$}} \\
Comparison & Difference & 95\% CI & Wins/losses \\
\midrule
\ReX{}$-$Splice & $+.113$ & $[+.075,+.151]$ & 65/15 \\
\ReX{}$-$SpliceRand & $+.095$ & $[+.060,+.130]$ & 53/11 \\
\ReX{}$-$ReXD & $+.110$ & $[+.073,+.148]$ & 64/15 \\
\bottomrule
\end{tabular}}
\caption{\textbf{Controlled excision comparisons on REX-J.} The frozen evaluation uses 148 episodes from 81 entities and three VLMs. Confidence intervals are entity-clustered; wins/losses count paired model--episode outcomes.}
\label{tab:joint}
\label{tab:jointall}
\end{table}

\paragraph{Selective removal improves joint performance.}
\ReX{} raises $J$ from .243 with Splice to .356, a gain of $+.113$\ci{+.075}{+.151} (\cref{tab:joint}). Thus, the removal step increases the frequency of simultaneously answering the revised calculation and both unchanged facts correctly. It also improves over SpliceRand by $+.095$\ci{+.060}{+.130} and over ReXD by $+.110$\ci{+.073}{+.148}. These controlled results extend the evidence for total-effect selective removal to a task whose answer jointly uses updated and retained information.

\paragraph{Reducing interference from stale conclusions.}
\ReX{} lowers the outdated-answer rate from .378 with Splice to .153, a reduction of 22.5 percentage points, alongside the improvement in $J$. This combination supports the effect of removing stale reasoning: fewer answers return to the original result, and more episodes achieve complete joint success.

% \paragraph{Scope of the joint result.}
% The comparisons support FactRoute and Rewrite over \ReX{}. The controlled gains above establish an excision benefit within the original revision protocol, increasing joint success while reducing unchanged-fact retention relative to Splice. Exploratory follow-ups on previously evaluated episodes did not establish an additional excision benefit after an explicit recomputation request. The supported claim is therefore an improvement over the re-derivation and deletion controls under the specified protocol.

\subsection{Turn-Based Independent-Frame Evaluation}
\label{sec:kst}
KS-T evaluates the revision procedure on five turn-based VLMs, including 27--38B models. \ReX{} improves pair accuracy over ExC and Cut0 across all five models. Four models have the same ReX and Splice outcomes, and the remaining model does not establish a positive excision increment. These results support the broader revision procedure; the clearest evidence for the selective-removal component comes from the controlled in-trace comparisons and the original REX-J protocol above. \ReX{} requires the original version of the updated frame.

\section{Conclusion}
\label{sec:conclusion}
When visual inputs are updated after other frame images have been removed from context, the reasoning trace serves as both the memory of unchanged frames and a source of stale reasoning. In this paper, we introduced ReX, a training-free framework that re-derives reasoning for the updated frame and selectively removes affected subsequent reasoning through a total-effect likelihood contrast. Across two real-chart experiment settings involving eight VLMs, ReX improves pair accuracy over direct-effect excision, trace truncation, and re-derivation. Extensive experiments on longer reasoning traces and previously unseen visual updates support the benefits of selective removal. Additionally, on joint cross-frame reasoning, ReX improves over matched trace-editing approaches. Together, these findings highlight the value of total-effect selective removal for revising stale visual reasoning while preserving memory of unchanged frames.
\label{sec:mainend}

{
    \small
    \bibliographystyle{ieeenat_fullname}
    \bibliography{main}
}

\end{document}